\documentclass[11pt]{article}

\usepackage[preprint]{acl}

\usepackage{times}
\usepackage{latexsym}
\usepackage[T1]{fontenc}
\usepackage[utf8]{inputenc}
\usepackage{microtype}
\usepackage{multirow}
\usepackage{inconsolata}
\usepackage{graphicx}

\usepackage{booktabs}
\usepackage{placeins}
\usepackage{amsmath}
\usepackage{amssymb}
\usepackage{mathtools}
\usepackage{amsthm}
\usepackage{xcolor}
\usepackage{algorithm}
\usepackage{algorithmic}

\definecolor{MyGreen}{RGB}{0,150,0}
\definecolor{MyRed}{RGB}{160,0,0}
\definecolor{MyGrey}{RGB}{128,128,128}

\newcommand{\negcol}[1]{\textcolor{MyRed}{#1}}

\theoremstyle{plain}

\theoremstyle{definition}

\theoremstyle{remark}

\title{Training-Free Correlation-Aware Parallel Decoding for Diffusion Language Models}

\author{%
  \small Vadim Alperovich\textsuperscript{1}\enspace
  Bulat Sharipov\textsuperscript{1}\enspace
  Ilya Makarov\textsuperscript{1}\enspace
  Georgy Mkrtchyan\textsuperscript{1}\enspace
  Nikolay Bushkov\textsuperscript{1}\\
  \small\bfseries Stanislav Moiseev\textsuperscript{1}%
}

\begin{document}
\maketitle

\stepcounter{footnote}
\footnotetext{T-Technologies, \url{https://t-tech.dev}.
  Correspondence to: Vadim Alperovich
  \textless\href{mailto:vmalperovich@gmail.com}{vmalperovich@gmail.com}\textgreater.}

\begin{abstract}

Masked Diffusion Language Models (MDLMs) enable highly parallel text generation, but parallel token updates often degrade coherence due to conditional independence assumptions during decoding. We introduce \textbf{CAPDEC} (\textbf{C}orrelation-\textbf{A}ware \textbf{P}arallel \textbf{DEC}oding), a training-free and model-agnostic decoding algorithm that accounts for cross-token dependencies without additional forward passes. CAPDEC formulates parallel decoding as a joint optimization problem balancing token confidence and dependency-aware penalties derived from decoder hidden-state similarity.

Across diverse benchmarks and architectures, CAPDEC consistently improves parallel generation quality while preserving efficiency. On ParallelBench, CAPDEC improves average scores by 11.7\%--27.1\% over standard decoding baselines. On LiveCodeBench, it improves pass@1 by 16.7\%--140.0\% and increases syntax-correct generation rates by up to 100.0\%, with less than 2\% throughput overhead.
\end{abstract}

\section{Introduction}

Autoregressive (AR) language models generate text sequentially, limiting inference-time parallelism and increasing latency for long outputs \citep{leviathan2023speculative,gu2018nonautoregressive}. Discrete diffusion language models (dLLMs) address this limitation by iteratively denoising masked tokens in parallel using bidirectional context \citep{austin2021structured,sahoo2024simple}. Recent large-scale masked diffusion models demonstrate competitive performance with autoregressive baselines while enabling substantially more parallel decoding \citep{nie2025large}.

\begin{figure*}[t]
  \centering
  \includegraphics[width=0.95\textwidth]{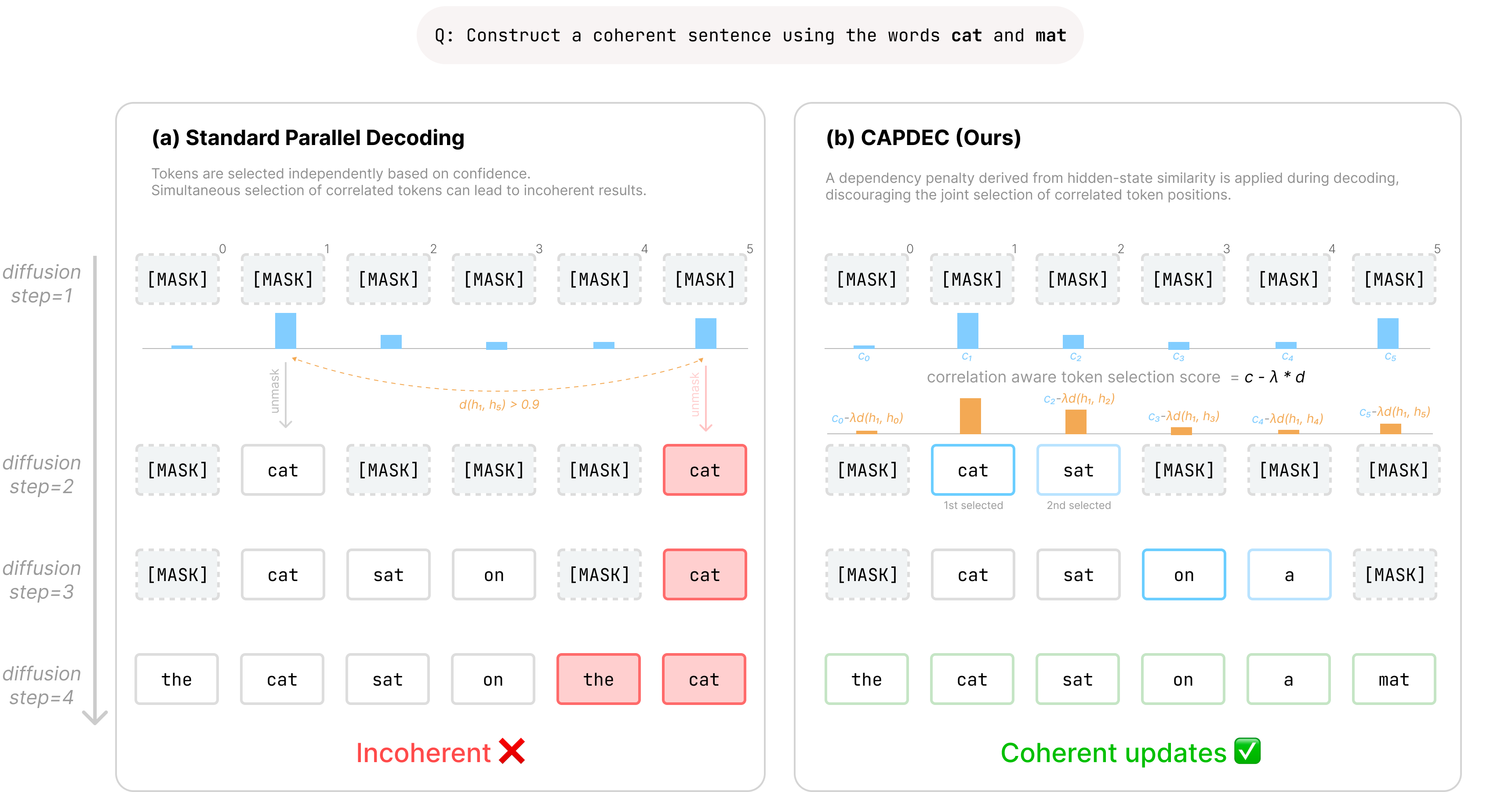}
  \caption{
    \textbf{CAPDEC mitigates incoherence in parallel decoding.}
    Left (a): Standard parallel decoding selects multiple tokens independently based on confidence, which can result in inconsistent predictions (e.g., selecting "cat" twice).
    Right (b): CAPDEC introduces a dependency-aware penalty based on hidden state similarity, reducing the chance of jointly selecting semantically correlated positions. This leads to more coherent and fluent generations during diffusion decoding.
  }
  \label{fig:capdec-overview}
\end{figure*}

The efficiency of masked diffusion language models (MDLMs) relies on a conditional independence assumption: tokens selected in parallel at each denoising step are decoded independently given the current context \citep{gu2018nonautoregressive,sahoo2024simple}. As a result, simultaneously generated positions cannot coordinate their predictions, which often leads to incoherent outputs. For example, when generating the phrase ``San Jose'' from two masked positions, independent sampling may produce repetitions such as ``San San'' or ``Jose Jose'' because both positions assign high probability to the same token (Figure~\ref{fig:capdec-overview}). Recent work on ParallelBench \citep{kang2025parallelbench} shows that such independence-induced errors substantially limit parallel decoding quality.

In this paper, we introduce \textbf{CAPDEC}, a \textbf{training-free and model-agnostic} decoding algorithm for masked diffusion language models. At each denoising step, CAPDEC selects the set of tokens to commit in parallel by trading off individual token confidence against pairwise dependencies among the candidates, favoring updates that are both confident and mutually compatible. Unlike prior methods that treat parallel positions independently, our approach explicitly accounts for these interactions, and does so without auxiliary models or additional forward passes. Across diverse benchmarks, CAPDEC consistently improves coherence and downstream task performance, narrowing the gap between parallel and autoregressive generation.

\begin{table*}[t]
\caption{
Main evaluation results using \textbf{4 tokens per diffusion step} across all models and benchmarks.
CAPDEC consistently improves generation quality on all testbeds compared
to vanilla confidence-based decoding, while incurring negligible inference overhead.
The $\Delta$Speed column reports the relative change in decoding throughput (TPS) with respect to vanilla decoding.
All models are evaluated using \textit{vanilla decoding}, except \textbf{LLaDA2.0}, which uses \textit{blockwise decoding} due to its training regime and block-structured attention mask.
}
\label{tab:main-results}
\vskip 0.1in
\centering
\small
\setlength{\tabcolsep}{3pt}
\renewcommand{\arraystretch}{0.95}
\begin{tabular}{lcccccccc}
\toprule
\textbf{Model} 
& \textbf{ParallelBench} 
& \multicolumn{2}{c}{\textbf{HumanEval}} 
& \multicolumn{2}{c}{\textbf{LiveCodeBench}} 
& \textbf{GSM8K} 
&  $\Delta$ \textbf{Speed} \\

\cmidrule(r){2-2}
\cmidrule(r){3-4}
\cmidrule(r){5-6}
\cmidrule(r){7-7}
\cmidrule(r){8-8}

& Score
& pass@1
& SyntaxRate
& pass@1
& SyntaxRate
& Score
&  \% \\

\midrule

LLaDA-8B 
& 49
& 0.17
& 0.82 
& 0.10 
& 0.75 
& 0.32 
&  \\

\quad + CAPDEC 
& 60
& 0.31
& 0.88
& 0.24
& 0.93 
& 0.61
& \negcol{-1.1\%} \\

\midrule

LLaDA2-Flash 
& 48 
& 0.38 
& 0.58 
& 0.54 
& 0.70 
& 0.23 
&  \\

\quad + CAPDEC 
& 61
& 0.47
& 0.65
& 0.63
& 0.83
& 0.42 
&  \negcol{-1.5\%} \\

\midrule

LLaDA-MoE 
& 60
& 0.23
& 0.94 
& 0.24
& 0.92 
& 0.27 
&  \\

\quad + CAPDEC 
& 67
& 0.54
& 0.98
& 0.38
& 0.90 
& 0.52 
&  \negcol{-1.3\%}\\

\midrule

DreamCoder 
& 48
& 0.35
& 0.88  
& 0.20
& 0.33 
& 0.08
&  \\

\quad + CAPDEC 
& 59
& 0.59
& 0.95 
& 0.32
& 0.66
& 0.33 
& \negcol{-2.0\%} \\

\bottomrule
\end{tabular}
\vskip -0.1in
\end{table*}

\section{Related Work}

\paragraph{Diffusion Language Models.}

Diffusion models have recently been extended from continuous domains to discrete text generation \citep{ho2020ddpm, song2021scorebased, li2022diffusionlm, austin2021structured}. In masked diffusion language models (MDLMs), generation proceeds through iterative denoising of masked tokens using bidirectional context \citep{sahoo2024simple, nie2025large}. Unlike autoregressive models, MDLMs enable parallel token prediction, offering potential latency advantages but introducing coherence challenges during parallel decoding.

Recent work demonstrates that diffusion language models can scale to billions of parameters and achieve competitive performance in both natural language and code generation \citep{nie2025large, xie2025dream}. Additional architectural and inference improvements, including block-wise decoding and mixture-of-experts approaches, further improve scalability and efficiency \citep{bie2025llada2}.

\paragraph{Sampling and decoding in MDLMs.}

A large body of work focuses on improving inference-time decoding without retraining the model. Existing approaches primarily rely on confidence-based token selection \citep{chang2022maskgit, sahoo2024simple}, uncertainty-aware heuristics, remasking strategies \citep{wang2025remasking}, or adaptive scheduling methods such as \emph{EB-Sampler} \citep{benhamu2025ebsampler}. These methods improve the quality--efficiency trade-off of parallel decoding, but generally treat token decisions independently and do not explicitly model dependencies between simultaneously generated positions.

\paragraph{Parallel generation and token consistency.}

Recent studies investigate the degradation caused by aggressive parallel decoding and introduce benchmarks for measuring the trade-off between generation quality and parallelism \citep{kang2025parallelbench}. Our work builds on this line of research by explicitly modeling cross-token interactions during decoding, enabling more coherent parallel generation without additional training or forward passes.

\section{Coherent Parallel Decoding}
In this section, we present \textbf{CAPDEC}, a decoding method designed to mitigate coherence degradation in parallel generation. We first review the basics of Masked Diffusion Language Models, then motivate the need for modeling cross-token dependencies, and finally formulate token selection as a constrained optimization problem.

\subsection{Preliminaries of MDLMs}
We follow the standard \emph{masked} (absorbing-state) discrete diffusion
formulation \citep{austin2021structured,lou2023discrete,sahoo2024simple,nie2025large}.
A clean sequence $x_0 = (x_0^{(1)}, \dots, x_0^{(L)}) \in \mathcal{V}^L$ is
progressively corrupted by replacing tokens with a mask symbol $[\mathtt{M}]$,
and a denoiser $p_\theta$ is trained to predict a categorical distribution
over $\mathcal{V}$ at every masked position, conditioned on the partially
observed sequence. At inference, generation proceeds over $T$ denoising
steps. Let $x_s \in (\mathcal{V} \cup \{[\mathtt{M}]\})^L$ be the partially
masked sequence at step $s$, and let
$\mathcal{M}_s = \{i : x_s^{(i)} = [\mathtt{M}]\}$
be the set of currently masked positions. A common decoding pattern is
\emph{confidence-based scheduling}~\citep{chang2022maskgit,sahoo2024simple}:
for each $i \in \mathcal{M}_s$, compute the marginal confidence
$c_i = \max_{v \in \mathcal{V}} p_\theta(x_0^{(i)} = v \mid x_s)$,
and commit the $n_s$ positions with the highest $c_i$ in parallel.
This baseline implicitly treats committed positions as conditionally
independent -- the assumption CAPDEC relaxes.

\subsection{Cross-Token Dependence in Parallel Decoding}

Standard MDLM decoding factorizes the joint over tokens committed in the
same step into a product of marginals, ignoring their interactions.
As a result, individually plausible tokens can be mutually incompatible.

ParallelBench~\citep{kang2025parallelbench} formalizes this cost.
If the target sequence is partitioned into $T$ disjoint sets $\{S_i\}_{i=1}^T$
decoded in parallel across steps, the minimum achievable KL divergence between
any factorized model and the data distribution is lower-bounded by the sum of
conditional total correlations:
\begin{equation}
\begin{aligned}
\min_\theta \; D_{\mathrm{KL}}\!\big(P_{\mathrm{data}}(Y\mid X)\,\|\,P_\theta(Y\mid X)\big)
\;\ge\;& \\
\sum_{i=1}^{T}
\mathbb{E}_{S_{<i}\sim P_{\mathrm{data}}}
\big[
C(S_i \mid X, S_{<i})
\big],
\end{aligned}
\end{equation}
where $C(\cdot)$ denotes the \emph{Conditional Total Correlation} of the tokens
in $S_i$. The bound is irreducible: no amount of additional capacity or training
data can eliminate it without reducing parallelism. Reducing the total
correlation among tokens committed in the same step is therefore the only
lever available at decoding time.

Computing $C(S_i \mid X, S_{<i})$ exactly is intractable, and prior work has
approximated it with a separately trained model~\citep{huang2022learning}.
We instead adopt the weaker goal of \emph{moving in the direction the bound
prescribes}: discouraging the joint selection of strongly dependent positions,
using a tractable proxy computed from a single forward pass.

\subsection{Combinatorial Formulation}
\label{sec:combinatorial}
To mitigate the independence assumption, we reformulate the token selection process as a joint optimization problem. Instead of selecting tokens solely by individual confidence, we seek a subset of tokens that are both individually confident and mutually compatible.

\paragraph{Setup.}
Fix a diffusion step $s$ and let $x_s \in (\mathcal{V}\cup\{[\mathtt{M}]\})^{L}$ be the current partially masked sequence. Denote the set of masked (candidate) positions by
\[
\mathcal{M}_s \;:=\; \{\, i \in \{1,\dots,L\} \;:\; x_s^{(i)} = [\mathtt{M}] \,\}.
\]
For each $i\in\mathcal{M}_s$, the model produces a predictive distribution $p_\theta(\cdot \mid x_s)$. Let $c_i$ be the per-position confidence score as defined in Section 3.1.
We introduce a pairwise dependency (correlation) score $d_{ij} \in [0, 1]$ for $i\neq j$, which quantifies the conflict or mutual dependence between positions $i$ and $j$. The specific instantiation of $d_{ij}$ is discussed in Section 4.

Let $n_s$ be the number of positions to commit at step $s$, and let $\lambda\ge 0$ be a trade-off parameter. Introduce binary decision variables $z_i\in\{0,1\}$ for $i\in\mathcal{M}_s$, where $z_i=1$ indicates that position $i$ is selected for an update.

\paragraph{Objective.}
We select exactly $n_s$ positions by solving the fixed-cardinality quadratic binary optimization problem:
\begin{align}
\max_{z}\quad 
& \sum_{i\in\mathcal{M}_s} c_i\, z_i \;-\; \lambda \sum_{\substack{i,j\in\mathcal{M}_s\\ i<j}} d_{ij}\, z_i z_j \label{eq:parallel_select_obj}\\
\text{s.t.}\quad 
& \sum_{i\in\mathcal{M}_s} z_i \;=\; n_s,\qquad
z_i \in \{0,1\}\ \ \forall i\in\mathcal{M}_s. \nonumber
\end{align}
This objective mirrors the \textit{Maximal Marginal Relevance} (MMR) criterion widely used in information retrieval to balance relevance with redundancy \citep{carbonell1998use}.

\paragraph{Greedy Approach.}
Directly maximizing Eq.~\ref{eq:parallel_select_obj} is NP-hard \citep{pardalos1992q01}. However, greedy strategies are known to perform effectively for diversity-promoting objectives in practice \citep{borodin2012max}.
We construct the update set incrementally: starting from $\mathcal{U}_s^{(0)}=\emptyset$, at iteration $t$ we add the position whose inclusion yields the largest marginal improvement relative to the positions already selected:
\begin{equation}
\begin{split}
    \Delta\!\left(i \mid \mathcal{U}_s^{(t)}\right)
    &= c_i \;-\; \lambda \sum_{j\in \mathcal{U}_s^{(t)}} d_{ij}, \\
    &\quad i \in \mathcal{M}_s \setminus \mathcal{U}_s^{(t)}.
\end{split}
\label{eq:greedy_marginal}
\end{equation}
This continues until $|\mathcal{U}_s^{(t)}|=n_s$, requiring only $O(n_s \cdot |\mathcal{M}_s|)$ operations. The full procedure is summarized in Algorithm~\ref{alg:capdec}.

\begin{algorithm}[t]
   \caption{CAPDEC: Correlation-Aware Parallel Decoding}
   \label{alg:capdec}
\begin{algorithmic}[1]
   \STATE {\bfseries Input:} Masked seq. $x_s$, indices $\mathcal{M}_s$, count $n_s$, penalty $\lambda$.
   \STATE {\bfseries Data:} Logits $P$ and hidden states $H$ from forward pass.
   \STATE {\bfseries Output:} Updated sequence $x_{s+1}$.

   \STATE \textbf{1. Pre-compute Metrics:} $\forall i, j \in \mathcal{M}_s$ compute:
   \STATE $v_i \gets \arg\max_{v} P_i(v)$; \quad $c_i \gets P_i(v_i)$; \quad $d_{ij} \gets |\cos(h_i, h_j)|$

   \STATE \textbf{2. Greedy Selection:} Initialize $\mathcal{U} \gets \emptyset$
   \FOR{$t = 1$ {\bfseries to} $n_s$}
      \STATE Select candidate maximizing marginal gain (Eq.~\ref{eq:greedy_marginal}):
      \STATE $k^\star \gets \operatornamewithlimits{arg\,max}_{k \in \mathcal{M}_s \setminus \mathcal{U}} \left( c_k - \lambda \sum_{j \in \mathcal{U}} d_{kj} \right)$
      \STATE $\mathcal{U} \gets \mathcal{U} \cup \{k^\star\}$
   \ENDFOR

   \STATE \textbf{3. Update:} $x_{s+1} \gets x_s$; \quad $x_{s+1}^{(i)} \gets v_i \,\, \forall i \in \mathcal{U}$
   \STATE \textbf{return} $x_{s+1}$
\end{algorithmic}
\end{algorithm}

\section{Algorithmic Design}
\label{sec:algorithm_design}

The formulation in Section~\ref{sec:combinatorial} leaves three design choices
unspecified:
(i) which signal to use as the pairwise dependency score $d_{ij}$
(\S\ref{sec:proxy-correlation}),
(ii) whether the resulting penalty actually fires on incoherent updates
(\S\ref{sec:proxy-trace}), and
(iii) how to schedule the penalty within a single decoding step
(\S\ref{sec:xi_schedule}).
This section addresses each in turn.

\subsection{Selecting the Dependency Proxy}
\label{sec:proxy-correlation}

A good proxy for $d_{ij}$ must (a) be computable from the single forward pass
that CAPDEC already performs and (b) track the true cross-token dependence
identified by the ParallelBench bound. We evaluate three candidates against a
direct, but expensive, measurement of that dependence.

\paragraph{Ground-truth dependency target.}
For two masked positions $i, j$ with top-1 predictions $t_i, t_j$, we define
the \emph{symmetric KL dependency} as the average shift in the predictive
distribution at one position when the other is committed:
\begin{equation}
d_{\text{true}}(i, j) = \tfrac{1}{2}\big[
D_{\mathrm{KL}}\!\big(p_i \,\|\, p_i^{j \to t_j}\big)
+ D_{\mathrm{KL}}\!\big(p_j \,\|\, p_j^{i \to t_i}\big)
\big],
\label{eq:true_dep}
\end{equation}
where $p_i = p_\theta(\cdot \mid x_s)_i$ and $p_i^{j \to t_j}$ denotes the same
distribution after unmasking $j$ to $t_j$. This signal requires two
conditioned forward passes per pair and is used only as ground truth, not at
runtime.

\paragraph{Candidate proxies and setup.}
We compare three signals available from the same forward pass that produces
the token logits: (i) \emph{self-attention}, the layer- and head-averaged
attention weight between positions $i$ and $j$, symmetrized as
$\tfrac{1}{2}(A_{ij} + A_{ji})$; (ii) \emph{logit cosine similarity}, the
absolute cosine similarity between the predictive logit vectors at $i$ and
$j$; and (iii) \emph{hidden-state cosine similarity}, the absolute cosine
similarity between the final decoder hidden states at $i$ and $j$. Absolute
values are used since we aim to detect the magnitude of coupling, not its
sign. To evaluate each proxy, we feed prompts from each benchmark to the
model with a masked generation suffix appended, run a single forward pass,
and form candidate pairs from the most confident mask positions -- the same
positions a confidence-based scheduler would actually consider committing
together. For every such pair, we record the three proxy values alongside
$d_{\text{true}}$ from Eq.~\ref{eq:true_dep}, and report Spearman (rank) and
Pearson (linear) correlations between each proxy and $d_{\text{true}}$
aggregated across pairs. Evaluation spans two masked diffusion models
(Dream-Coder-7B, LLaDA-MoE-7B-A1B) and four generation domains covering math
reasoning (GSM8K, MATH500), code (HumanEval), and open-ended dialogue
(MT-Bench). 

\paragraph{Results.}
Table~\ref{tab:proxy-correlation} shows that hidden-state cosine
similarity achieves the strongest correlation with the symmetric KL
dependency target for both model families and both correlation metrics. The
attention and logit proxies are less stable across models: logit similarity is
competitive for Dream-Coder under Spearman correlation, but degrades on
LLaDA-MoE, while hidden-state similarity remains consistently strongest.

We therefore instantiate the dependency score in CAPDEC as
\begin{equation}
    d_{ij} \;=\; \left| \frac{\mathbf{h}_i \cdot \mathbf{h}_j}{\|\mathbf{h}_i\| \, \|\mathbf{h}_j\|} \right|,
    \label{eq:similarity_metric}
\end{equation}
the absolute cosine similarity of the final decoder hidden states, and use
this definition throughout the remainder of the paper.

\begin{table}[t]
\caption{
Average correlation with the symmetric KL dependency target
(Eq.~\ref{eq:true_dep}).
}
\label{tab:proxy-correlation}
\vskip 0.05in
\centering
\scriptsize
\setlength{\tabcolsep}{2.5pt}
\renewcommand{\arraystretch}{0.95}
\begin{tabular}{lcccccc}
\toprule
\multirow{2}{*}{\textbf{Model}}
& \multicolumn{3}{c}{\textbf{Spearman} $\rho$ $\uparrow$}
& \multicolumn{3}{c}{\textbf{Pearson} $r$ $\uparrow$} \\
\cmidrule(lr){2-4} \cmidrule(lr){5-7}
& Attn. & Logit & Hidden & Attn. & Logit & Hidden \\
\midrule
DreamCoder
& 0.379 & 0.467 & \textbf{0.664}
& 0.255 & 0.287 & \textbf{0.543} \\
LLaDA-MoE
& 0.377 & 0.246 & \textbf{0.597}
& 0.413 & 0.151 & \textbf{0.579} \\
\bottomrule
\end{tabular}
\vskip -0.1in
\end{table}

\subsection{Downstream Validation}
\label{sec:proxy-downstream}

The probe in \S\ref{sec:proxy-correlation} establishes that hidden-state
similarity is the strongest \emph{predictor} of true dependence. We next
verify that this advantage transfers to actual decoding quality: integrating
each candidate proxy into the greedy selection of
Algorithm~\ref{alg:capdec} and evaluating on ParallelBench
(Dream-Coder-Instruct-7B, $k{=}4$).
Table~\ref{tab:ablation_metric} shows that hidden-state similarity is also the
strongest signal end-to-end, lifting the average score from $51$
(self-attention) and $54$ (logit similarity) to $66$. The two layers of
evidence agree: the proxy that best tracks the symmetric KL dependency is
also the proxy that yields the most coherent generations.

\begin{table}[h]
\caption{
ParallelBench score when each proxy is plugged
into Algorithm~\ref{alg:capdec}.}
\label{tab:ablation_metric}
\centering
\small
\setlength{\tabcolsep}{8pt}
\renewcommand{\arraystretch}{0.95}
\begin{tabular}{lc}
\toprule
\textbf{Dependency Proxy} $d_{ij}$ & \textbf{Avg.\ Score} \\
\midrule
Self-attention            & 51 \\
Logit cosine similarity   & 54 \\
\textbf{Hidden-state cosine similarity} & \textbf{66} \\
\bottomrule
\end{tabular}
\end{table}

\subsection{Trace-Level Validation}
\label{sec:proxy-trace}

We additionally verify that the chosen proxy fires \emph{on the right
positions} during decoding, by inspecting traces on the \textit{Shuffle} task
of ParallelBench, which is explicitly designed to expose
conditional-independence failures. For each generation from
Dream-Coder-Instruct-7B with $n_s = 4$, we approximate the intended target as
the valid permutation of input items with the lowest edit distance to the
output, and classify each generated token as \emph{correct} or
\emph{erroneous} relative to this target. We then compute, at each diffusion
step, the mean CAPDEC penalty
$\sum_{j \in \mathcal{U}} d_{ij}$ separately over the two classes of tokens.

\begin{figure}[ht]
    \centering
    \includegraphics[width=0.5\linewidth]{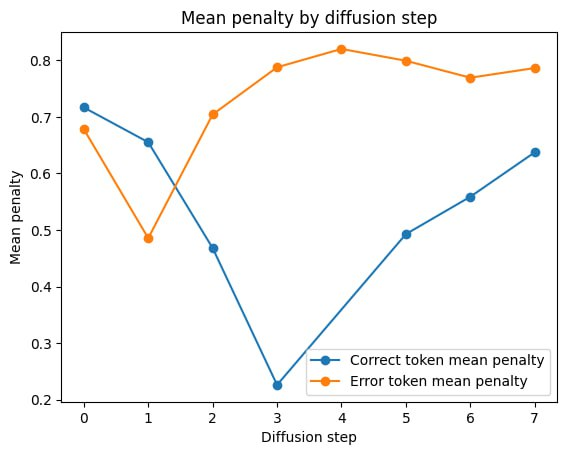}
    \caption{
    \textbf{Penalty fires on incoherent tokens.}
    Mean CAPDEC penalty for correct vs.\ erroneous tokens across diffusion
    steps on Shuffle. 
    }
    \label{fig:shuffle_penalty_distribution}
\end{figure}

As shown in Figure~\ref{fig:shuffle_penalty_distribution}, erroneous tokens
receive systematically higher penalties than correct tokens throughout
decoding. The proxy therefore not only correlates with true dependence in
aggregate (\S\ref{sec:proxy-correlation}) and improves downstream quality
(\S\ref{sec:proxy-downstream}), but also acts on the specific positions
responsible for incoherent updates.

\subsection{The $\xi$ Schedule.}
\label{sec:xi_schedule}
While the formulation in Section 3.3 treats $\lambda$ (equals $1$ by default) as a fixed trade-off parameter,
we find that decaying the penalty weight within a single decoding step further
stabilizes selection under high parallelism. Concretely, at greedy iteration $t$ of
Algorithm~\ref{alg:capdec} (line 9), we scale the penalty weight by
$\xi^{\max(t-2,\,0)}$, so the marginal-gain criterion in
Eq.~\ref{eq:greedy_marginal} becomes
\begin{equation}
    \Delta\!\left(i \mid \mathcal{U}_s^{(t)}\right)
    = c_i \;-\; \lambda \cdot \xi^{\max(t-2,\,0)}
      \sum_{j \in \mathcal{U}_s^{(t)}} d_{ij},
\label{eq:xi_schedule}
\end{equation}
where $t$ indexes the current selection within the step (starting from $1$), $c_i$ is
the token confidence, and $d_{ij}$ is the hidden-state cosine similarity.
The motivation is to prevent the accumulated pairwise penalty from dominating the
confidence term as the selected set $\mathcal{U}$ grows.
For $k=4$ (Tables~\ref{tab:main-results} and~\ref{tab:parallelbench-tasks}) we use the
constant schedule $\xi=1$; the decay is applied only under aggressive parallelism
($k\geq 8$) and confidence-threshold decoding
(Tables~\ref{tab:k-scaling} and~\ref{tab:quality-vs-parallelism-conf}).

\paragraph{Sensitivity Analysis.}
Table~\ref{tab:xi-ablation} reports ParallelBench scores across
$\xi \in \{0.3, 0.5, 0.7, 0.9\}$ for LLaDA-8B and DreamCoder at $k=4$ and $k=8$.
CAPDEC consistently outperforms naive confidence-based decoding for every tested
value, indicating robustness to this hyperparameter, with $\xi=0.7$ achieving the best
balance between confidence and dependency penalization across models and parallelism
levels.

\begin{table}[h]
\caption{
Sensitivity of CAPDEC to the decay multiplier $\xi$ on ParallelBench. The \emph{naive} row is vanilla
confidence-based decoding.
}
\label{tab:xi-ablation}
\centering
\small
\setlength{\tabcolsep}{5pt}
\renewcommand{\arraystretch}{0.95}
\begin{tabular}{lcccc}
\toprule
$\xi$
& \multicolumn{2}{c}{\textbf{LLaDA-8B}}
& \multicolumn{2}{c}{\textbf{DreamCoder}} \\
\cmidrule(r){2-3} \cmidrule(r){4-5}
 & $k{=}4$ & $k{=}8$ & $k{=}4$ & $k{=}8$ \\
\midrule
naive & 49 & 33 & 48 & 40 \\
0.3   & 55 & 35 & 52 & 40 \\
0.5   & 57 & 37 & 55 & 41 \\
\textbf{0.7}   & \textbf{59} & \textbf{41} & \textbf{57} & \textbf{43} \\
0.9   & 60 & 37 & 58 & 40 \\
\bottomrule
\end{tabular}
\vskip -0.05in
\end{table}

\section{Experiments}

\begin{table*}[t]
\caption{
Comparison of CAPDEC with prior dependency- and efficiency-aware samplers on
ParallelBench (PB) and HumanEval (HE), namely ReMDM~\citep{wang2025remasking} and
EB-Sampler~\citep{benhamu2025ebsampler}. All methods use the same pretrained model; CAPDEC and the confidence-based baseline use a fixed budget of $k=4$ tokens per step, while EB-Sampler adaptively determines how many tokens to unmask at each step. TPS denotes decoding throughput in
tokens-per-second, reported separately for each benchmark since sequence lengths
differ. Dashes indicate configurations outside the operating range of the method
(EB at $\gamma{=}0.05$ collapses to near-sequential decoding on PB;
EB at $\gamma{=}0.7$ produces too few syntactically valid programs on HE to report
meaningful pass@1).
}
\label{tab:sampler-comparison}
\vskip 0.1in
\centering
\small
\setlength{\tabcolsep}{4pt}
\renewcommand{\arraystretch}{0.95}
\begin{tabular}{llcccccc}
\toprule
\textbf{Model} & \textbf{Decoding}
& \multicolumn{2}{c}{\textbf{ParallelBench}}
& \multicolumn{3}{c}{\textbf{HumanEval}} \\
\cmidrule(r){3-4} \cmidrule(r){5-7}
& & Score & TPS & pass@1 & SyntaxRate & TPS \\
\midrule
LLaDA-8B
  & conf-based (baseline)        & 49  & 130 & 0.17 & 0.82 & 61 \\
  & ReMDM                        & 49  & 118 & 0.18 & 0.87 & 59 \\
  & EB-Sampler ($\gamma{=}0.05$) & --- & --- & 0.12 & 0.99 & 45 \\
  & EB-Sampler ($\gamma{=}0.7$)  & 63  & 128 & ---  & ---  & --- \\
  & \textbf{CAPDEC (ours)}       & 60  & 125 & 0.31 & 0.88 & 60 \\
\midrule
DreamCoder-7B
  & conf-based (baseline)        & 48  & 129 & 0.35 & 0.88 & 55 \\
  & ReMDM                        & 55  & 125 & 0.37 & 0.88 & 54 \\
  & EB-Sampler ($\gamma{=}0.05$) & --- & --- & 0.39 & 0.96 & 83 \\
  & EB-Sampler ($\gamma{=}0.7$)  & 55  & 106 & ---  & ---  & --- \\
  & \textbf{CAPDEC (ours)}       & 59  & 124 & 0.59 & 0.95 & 55 \\
\bottomrule
\end{tabular}
\vskip -0.1in
\end{table*}

In this section, we empirically validate the effectiveness of \textbf{CAPDEC} in mitigating coherence degradation during parallel generation. We conduct a comprehensive evaluation across code generation, mathematical reasoning, and constrained text manipulation tasks. We also report the changes in inference speed to quantify the latency impact of our method.

\subsection{Experimental Setup}

\paragraph{Models.}
We evaluate our method on a diverse set of Masked Diffusion Language Models (MDLMs) to demonstrate model-agnostic applicability. Specifically, we utilize: LLaDA-8B \citep{nie2025large}, LLaDA-MoE \citep{bie2025llada2}, LLaDA2-Flash, and DreamCoder-Instruct-7B \citep{xie2025dream}. All experiments for 7B/8B models were conducted on a single NVIDIA A100-SXM4 (80GB) GPU. Experiments for LLaDA2-Flash were distributed across 4 NVIDIA A100 GPUs due to memory constraints.

\paragraph{Benchmarks.}

We evaluate CAPDEC on benchmarks targeting coherence-sensitive parallel generation, code synthesis, and reasoning.

\textbf{ParallelBench}~\citep{kang2025parallelbench} evaluates the trade-off between parallelism and generation quality in diffusion language models across 17 tasks spanning list manipulation, text generation, and global constraint satisfaction. We report per-task scores and macro-average results on the standard $0$--$100$ scale.

\textbf{HumanEval}~\citep{chen2021evaluating} contains 164 Python programming problems. We report \textbf{pass@1} and \textbf{Syntax Correct Rate}, which captures structural consistency under parallel decoding.

\textbf{LiveCodeBench}~\citep{jain2024livecodebench} is a contamination-free competitive programming benchmark collected after most model training cutoffs. We evaluate the \emph{Easy} subset using \textbf{pass@1} and Syntax Correct Rate, since current diffusion models rarely produce executable solutions on harder subsets.

\textbf{GSM8K}~\citep{cobbe2021training} evaluates multi-step mathematical reasoning on grade-school math word problems.

\subsection{Baselines}

We compare \textbf{CAPDEC} against standard MDLM decoding strategies and recent inference-time samplers. 
The primary baseline is confidence-based decoding~\citep{chang2022maskgit, sahoo2024simple}, which commits the top-$k$ positions by marginal confidence ($k=4$ by default), implicitly assuming independence among parallel updates. 
We additionally evaluate confidence-threshold decoding, which demasks all positions above a threshold $\tau$, and blockwise decoding~\citep{bie2025llada2}, applying CAPDEC within fixed-size blocks to test long-context compatibility. 
We also compare with ReMDM~\citep{wang2025remasking}, using the recommended max-capped schedule with $\eta_{\mathrm{cap}}=0.04$, and EB-Sampler~\citep{benhamu2025ebsampler}, reporting two operating points, $\gamma=0.05$ and $\gamma=0.7$, to cover its quality--speed frontier.

\subsection{Results}

Table~\ref{tab:main-results} reports the main evaluation results on ParallelBench, HumanEval, LiveCodeBench, and GSM8K.
All experiments are conducted using a fixed parallelism of 4 tokens per diffusion step across all models.

Across all evaluated masked diffusion language models, CAPDEC consistently outperforms vanilla confidence-based decoding.
The most pronounced improvements are observed on ParallelBench, where CAPDEC improves the average score by
$7$--$13$ points, indicating substantially improved robustness to coherence degradation under parallel decoding.

On code generation benchmarks, CAPDEC yields significant gains in both functional correctness and syntactic validity.
In particular, CAPDEC improves \texttt{pass@1} on LiveCodeBench by up to $2.5\times$ relative to vanilla decoding, while also substantially increasing the syntax-correct rate.
Similar trends are observed on HumanEval, where CAPDEC consistently improves both metrics across all models.

CAPDEC also improves performance on GSM8K for all evaluated models, suggesting that dependency-aware token selection
benefits not only syntactic coherence but also multi-step reasoning.
Importantly, these quality improvements are achieved with negligible inference overhead, with decoding throughput
changes within $2\%$ relative to vanilla decoding.

\paragraph{Robustness to Increased Parallelism.}
Table~\ref{tab:k-scaling} analyzes the impact of increasing the number of tokens generated per diffusion step.
While vanilla decoding exhibits a sharp degradation in quality as parallelism increases, CAPDEC maintains
substantially higher performance across all settings.

In particular, when increasing parallelism from $k=2$ to $k=8$, CAPDEC consistently reduces the quality drop on
ParallelBench for both LLaDA-8B and DreamCoder.
At $k=4$ and $k=8$, CAPDEC improves average scores by up to $10$ -- $11$ points compared to vanilla decoding,
demonstrating improved stability under aggressive multi-token updates.
These results indicate that explicitly accounting for cross-token dependencies significantly mitigates the failure modes induced by the conditional independence assumption in parallel decoding.

A complementary view on robustness is provided by confidence-threshold decoding, where at each diffusion step
only tokens whose confidence exceeds a predefined threshold are demasked, resulting in a variable number of
tokens updated in parallel.
Table~\ref{tab:quality-vs-parallelism-conf} reports results under this adaptive parallelism regime.

While vanilla decoding remains unstable across thresholds, CAPDEC consistently achieves
higher ParallelBench scores for all confidence levels.
These results indicate that dependency-aware token selection is particularly effective when the degree of
parallelism varies dynamically during inference.

Comparison with recent samplers. Table~\ref{tab:sampler-comparison} compares CAPDEC with ReMDM and EB-Sampler. 
This comparison should be interpreted with an important distinction in mind: EB-Sampler adaptively changes both which tokens and how many tokens are unmasked at each diffusion step, whereas CAPDEC keeps the parallelism budget fixed ($k=4$) and only modifies the position-selection rule. 
Thus, EB-Sampler can reduce the number of committed tokens in high-uncertainty states and increase it when more predictions are reliable, while CAPDEC tests whether dependency-aware selection improves coherence under the same fixed token budget.

Under this stricter setting, CAPDEC remains competitive on ParallelBench and gives consistent gains in HumanEval pass@1, suggesting that dependency-aware selection is complementary to adaptive token-count scheduling.

Table~\ref{tab:parallelbench-tasks} provides a fine-grained analysis on representative ParallelBench tasks.
CAPDEC yields large absolute gains on \textit{Shuffle}, a task explicitly designed to expose conditional-independence
failures, improving scores by $+35$--$56$ points across all models.
Substantial improvements are also observed on Words-to-Sentence (W2S), indicating improved compositional and
grammatical consistency under parallel decoding.
On Puzzles, which require global logical consistency, CAPDEC improves or preserves performance across models,
suggesting that dependency-aware selection does not trade off logical constraints for syntactic gains.

\begin{table}[t]
\caption{
ParallelBench average score and decoding throughput (TPS) versus the number
of tokens generated per step ($k$). CAPDEC maintains higher quality under
increased parallelism. Results use the decreasing $\xi$ schedule ($\xi=0.7$).
}
\label{tab:k-scaling}
\vskip 0.05in
\centering
\scriptsize
\setlength{\tabcolsep}{3pt}
\renewcommand{\arraystretch}{0.95}
\resizebox{\columnwidth}{!}{%
\begin{tabular}{lcccccccc}
\toprule
\multirow{2}{*}{\textbf{Model}}
& \multicolumn{2}{c}{$k=1$}
& \multicolumn{2}{c}{$k=2$}
& \multicolumn{2}{c}{$k=4$}
& \multicolumn{2}{c}{$k=8$} \\
\cmidrule(lr){2-3}
\cmidrule(lr){4-5}
\cmidrule(lr){6-7}
\cmidrule(lr){8-9}
& Score & TPS & Score & TPS & Score & TPS & Score & TPS \\
\midrule
LLaDA-8B      & 70 & 33 & 59 & 63 & 49 & 130 & 33 & 248 \\
+ CAPDEC      & 70 & 33 & 68 & 64 & 59 & 124 & 41 & 240 \\
\midrule
DreamCoder    & 74 & 33 & 61 & 64 & 48 & 129 & 40 & 254 \\
+ CAPDEC      & 74 & 33 & 67 & 64 & 57 & 123 & 43 & 242 \\
\bottomrule
\end{tabular}%
}
\vskip -0.1in
\end{table}

\begin{table}[t]
  \caption{
ParallelBench results at different demasking confidence thresholds on \textbf{LLaDA2.0-Flash}. 
CAPDEC reduces quality degradation. 
LLaDA2.0 is used since it natively supports confidence-threshold decoding. 
All runs use a decreasing $\xi$ schedule ($\xi=0.7$).
}
  \label{tab:quality-vs-parallelism-conf}
  \centering
  \small
  \begin{tabular}{lcccc}
    \toprule
    \textbf{Model} & \multicolumn{4}{c}{\textbf{Confidence Threshold}} \\
    \cmidrule(r){2-5}
     & 1.0 & 0.9 & 0.75 & $\Delta$ \textbf{Speed} \\
    \midrule

    LLaDA2-Flash           
    & 54 & 55 & 54 &  \\

    \quad + CAPDEC       
    & 64 & 63 & 60 & \negcol{-2.1\%} \\

    \bottomrule
  \end{tabular}
  \vskip -0.1in
\end{table}

\begin{table}[t]
  \caption{
    ParallelBench results by task category. CAPDEC improves performance across syntactic, compositional and logical reasoning tasks. 
    Scores for Words-to-Sentence (W2S) and Puzzles represent the mean accuracy aggregated over multiple subtasks.
    }

  \label{tab:parallelbench-tasks}
  \centering
  \small
  \begin{tabular}{lccc}
    \toprule
    \textbf{Model} & \textbf{Shuffle} & \textbf{W2S} & \textbf{Puzzles} \\
    \midrule
    LLaDA-8B                & 24 & 43 & 15 \\
    \quad + CAPDEC      & 82  & 58   & 32 \\
    \midrule
    DreamCoder           & 5 & 17 & 0 \\
    \quad + CAPDEC       & 57 & 51 & 0 \\
    
    \midrule
    LLaDA2-Flash             & 40 & 27 & 11 \\
    \quad + CAPDEC       & 76 & 61 & 27 \\

    \midrule
    LLaDA-MoE             & 25 & 37 & 62 \\
    \quad + CAPDEC       & 78 & 66 & 66 \\
    \bottomrule
  \end{tabular}
  \vskip -0.1in
\end{table}

Table~\ref{tab:blockwise} evaluates CAPDEC under both vanilla and blockwise decoding.
CAPDEC consistently improves performance in both regimes, with gains persisting under blockwise generation where
parallel decoding is applied within restricted context.
Notably, the improvements are strongest for LLaDA2.0-Flash, indicating that dependency-aware decoding remains
effective and compatible with block-structured generation.

Overall, these results confirm that CAPDEC improves robustness to parallel decoding independently of considered
underlying generation setups.

\begin{table}[t]
\caption{
Evaluation under vanilla and blockwise generation.
CAPDEC improves both regimes.
}
\label{tab:blockwise}
\vskip 0.05in
\centering
\scriptsize
\setlength{\tabcolsep}{4pt}
\renewcommand{\arraystretch}{0.95}
\resizebox{\columnwidth}{!}{%
\begin{tabular}{llccc}
\toprule
\textbf{Model} & \textbf{Setup} & \textbf{PB} & \multicolumn{2}{c}{\textbf{LCB}} \\
\cmidrule(lr){4-5}
 & & Avg. Score & pass@1 & Syntax \\
\midrule
DreamCoder & Vanilla   & 48 & 0.20 & 0.33 \\
+ CAPDEC   & Vanilla   & 59 & 0.32 & 0.66 \\
DreamCoder & Blockwise & 45 & 0.18 & 0.46 \\
+ CAPDEC   & Blockwise & 53 & 0.24 & 0.68 \\
\bottomrule
\end{tabular}%
}
\vskip -0.1in
\end{table}

\section{Conclusion}

We identify conditional independence in parallel decoding as a key source of coherence degradation in masked diffusion language models.
To address this issue, we introduce \textbf{CAPDEC}, a training-free and model-agnostic decoding strategy that accounts for cross-token dependencies during inference without additional forward passes.

By combining token quality and dependency-aware selection, CAPDEC consistently improves coherence and downstream performance across language and code generation benchmarks while preserving the efficiency advantages of parallel diffusion decoding.
Compared with recent dependency- and efficiency-aware samplers, CAPDEC achieves a stronger quality--throughput trade-off by directly targeting cross-token interactions.

Future work may extend dependency-aware decoding beyond position selection to reasoning over full token assignments and richer dependency structures.

\section*{Limitations}
CAPDEC is a decoding-time method and therefore depends on the quality of the underlying masked diffusion language model. It does not correct errors that are already strongly preferred by the model distribution, and its effectiveness may vary with the choice of the dependency weight $\lambda$, the decoding schedule, and the model architecture. Our dependency metric uses hidden-state cosine similarity as a tractable proxy rather than directly estimating conditional total correlation, so it should be interpreted as a practical signal for reducing harmful parallel updates rather than a faithful measurement of true token dependence. While the greedy selection step has complexity $O(n_s \cdot |\mathcal{M}_s|)$, in the long-context regime CAPDEC operates within blockwise decoding (Table~\ref{tab:blockwise}), so $|\mathcal{M}_s|$ is bounded by the block size rather than the full sequence length and the overhead remains independent of total context length. Finally, our code-generation evaluation on LiveCodeBench focuses on the Easy subset because current diffusion language models rarely produce executable solutions on harder subsets, leaving broader evaluation on more capable future diffusion models for future work.

\bibliography{main}

\end{document}